\documentclass[journal]{IEEEtran}
\usepackage[OT1]{fontenc}
\usepackage{cite}
\usepackage{amsmath,amssymb}
\usepackage{graphicx}
\usepackage{booktabs}
\usepackage{multirow}
\usepackage{array}
\usepackage{makecell}
\usepackage[table]{xcolor}
\usepackage{url}
\usepackage{algorithm}
\usepackage{algpseudocode}
\usepackage{float}
\usepackage{stfloats}
\graphicspath{{figures/}}
\renewcommand{\dbltopfraction}{0.85}
\renewcommand{\dblfloatpagefraction}{0.8}
\newcommand{\Ms}{M_{\mathrm{s}}}
\newcommand{\Ml}{M_{\mathrm{l}}}
\newcommand{\es}{e_{\mathrm{s}}}
\newcommand{\el}{e_{\mathrm{l}}}
\newcommand{\pp}{\,pp}
\newtheorem{proposition}{Proposition}

\begin{document}
\raggedbottom

\title{CG-DIS: Confidence-Gated Dynamic Inference for Energy-Efficient Large Language Models on Consumer Laptops}

\author{Sghir~Abderrahman, Anouar~Imel, Fuad~A.~M.~Al-Yarimi, Muhammad~Uzair, Muhammad~Adil, Ali~Khan,~and~Izhar~Ahmed~Khan$^{\ast}$%
\thanks{S.~Abderrahman, M.~Uzair, A.~Khan, and I.~A.~Khan are with the College of Computer Science and Technology, Nanjing University of Aeronautics and Astronautics, Nanjing, People's Republic of China (e-mail: \{abde44, alikhan, muhammaduzair, izhar\}@nuaa.edu.cn).}%
\thanks{A.~Imel is with the School of Information and Communication Engineering, University of Electronic Science and Technology of China, Chengdu, China (e-mail: 202524010105@std.uestc.edu.cn).}%
\thanks{F.~A.~M.~Al-Yarimi is with the Applied College, King Khalid University, Muhayel Aseer, Saudi Arabia (e-mail: falyarimi@kku.edu.sa).}%
\thanks{M.~Adil is with the College of Intelligence and Computing, Tianjin University, Tianjin 300350, China (e-mail: 6122000014@tju.edu.cn).}%
\thanks{$^{\ast}$Corresponding author: Izhar Ahmed Khan.}%
}

\markboth{Preprint}{Abderrahman \MakeLowercase{\textit{et al.}}: CG-DIS: Confidence-Gated Dynamic Inference on Consumer Laptops}

\maketitle

\begin{abstract}
Consumer laptops can now keep a small and a large language model resident on one GPU, but answering every request with the large model costs 4.6 times more energy. Routers that pick the model from the prompt barely help: across five benchmarks they gain less than 0.6 points over random routing, because for two models of the same family the prompt says little about which model is needed. We present CG-DIS, a confidence-gated dynamic inference system that lets the small model answer first and escalates only when its probability for its own answer falls below a calibrated gate, with no router model and no extra memory. We prove that at a fixed escalation budget only the ranking of the gate signal matters, give a two-measurement energy model that predicts the measured saving to within one point, and replace brittle temperature thresholds with a battery- and thermal-aware controller with hysteresis. In a prospective test on an RTX 5060 laptop with Qwen2.5-1.5B and -7B, on 4,000 questions unseen during calibration and with GPU energy measured through NVML, CG-DIS keeps 60.3\% of requests on the small model, cuts energy by 40.8\% and answers 45\% faster for 2.9 points of accuracy. It is 2.4--3.6 points more accurate than prompt routers, including RouteLLM-BERT ($p<10^{-6}$), and spends 43\,J per additional correct answer against 61--79\,J.
\end{abstract}

\begin{IEEEkeywords}
Consumer electronics, energy efficiency, large language models, model cascades, battery-aware computing.
\end{IEEEkeywords}

\begin{figure*}[t]
\centering
\includegraphics[width=0.78\textwidth]{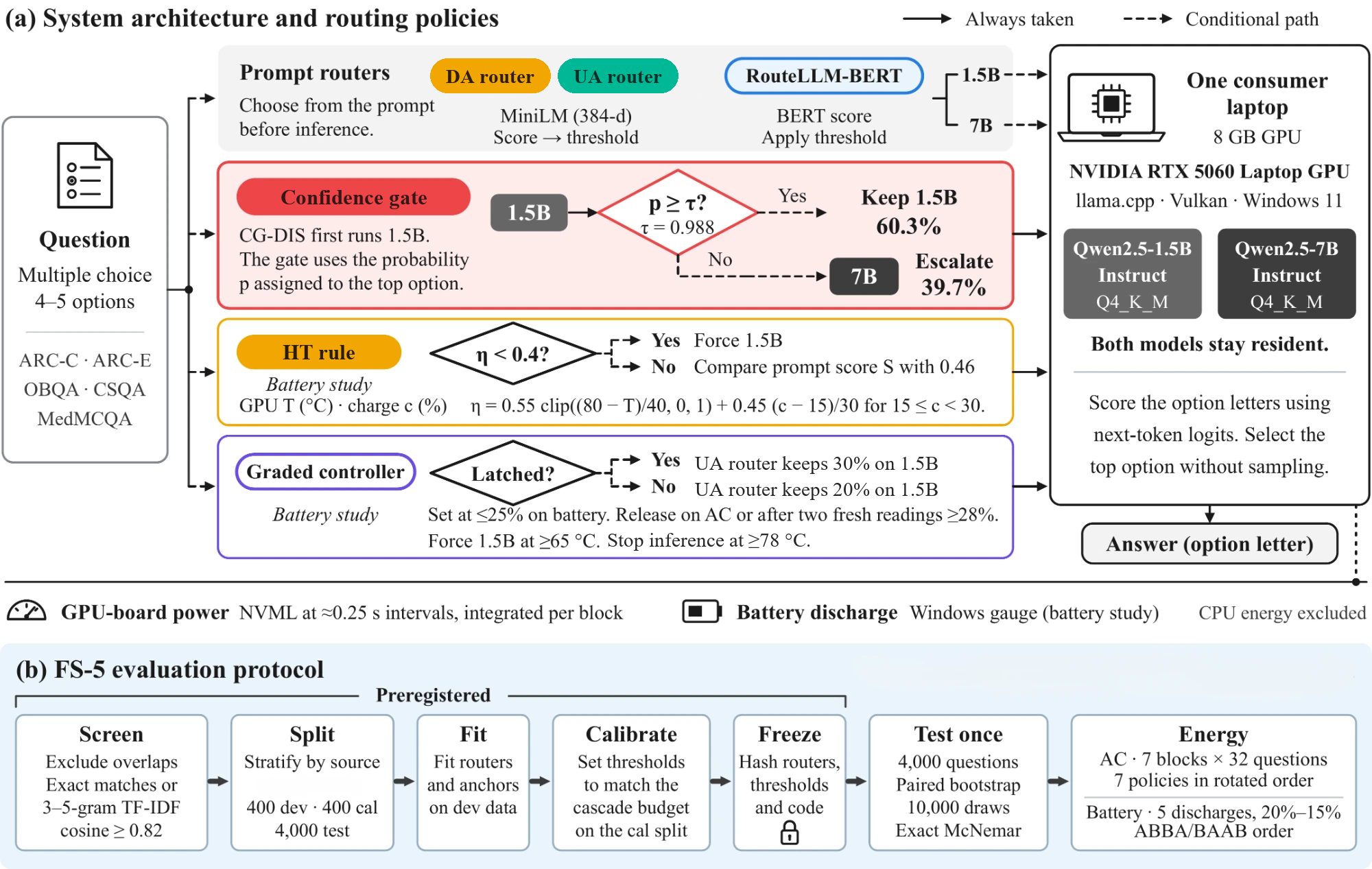}
\caption{CG-DIS system and protocol. (a) Four request policies on one laptop with both Qwen2.5 models resident: prompt routers decide before any model runs; the CG-DIS confidence gate lets 1.5B answer first and escalates when $p<\tau=0.988$ (39.7\% of FS-5 requests); the HT rule and the graded controller were run in the battery study. GPU-board power is sampled through NVML and integrated per block. (b) Protocol: overlap screening, a source-stratified split, fitting on development data, calibration, freezing with file hashes, a single scoring of the test set, and energy runs on AC and battery power.}
\label{fig:system}
\end{figure*}

\section{Introduction}
\IEEEPARstart{L}{arge} language models (LLMs) are moving from data centres onto consumer devices. Local inference keeps personal data on the device, works offline and has no per-query cost, and lightweight large models for consumer devices have become a focus of this journal~\cite{zhu2025editorial}. Energy is the price of local inference. On our test laptop the 7B model used 9.33\,J of GPU-board energy per request and the 1.5B model 2.04\,J, a ratio of 4.6. For a battery-powered device this difference decides how long an assistant can run.

A device that holds two models of the same family can answer easy requests with the small one and hard requests with the large one. The common way to choose is a router that reads the prompt before inference~\cite{routellm,hybridllm,uniroute,greenserv}, often combined with a fixed battery and temperature threshold. A large 2026 benchmark found that most routers fail to outperform simple baselines~\cite{llmrouterbench}, and our tests show why (Section~\ref{sec:evidence}): for two models of the same family, the text of a question says little about whether the small model will answer it correctly.

Our confidence-gated dynamic inference system (CG-DIS) changes where the decision is made. The small model answers every request, and the request is escalated to the large model only when the probability the small model assigns to its own answer falls below a calibrated gate. The deferral rule is known from cascade research~\cite{jitkrittum2023,gupta2024}; missing is evidence of how it behaves on a consumer device, against prompt routers, with measured energy and under battery and thermal constraints. Fig.~\ref{fig:system} shows the system and Fig.~\ref{fig:concept} the idea. Our contributions are:
\begin{enumerate}
\item \emph{A measured on-device comparison of answer-first gating and prompt routing, with its explanation.} On one 8\,GB laptop GPU, the small model's option probability finds the requests worth escalating (precision 30.0\% against 15.1--22.1\%), while prompt routers gain less than 0.6 points over random routing within each benchmark; Proposition~\ref{prop:opt} shows that at a fixed budget only the ranking of the gain of escalation matters.
\item \emph{An energy model for consumer devices.} A model built from two per-request measurements gives a break-even condition and predicts the measured saving to within one point (39.8\% against 40.8\%); joules per additional correct answer compares policies with one number.
\item \emph{A battery- and thermal-aware graded controller.} A charge latch with hysteresis and temperature guards replaces a hard temperature--battery threshold, which switches models on a 1\,$^\circ$C change in GPU temperature.
\item \emph{Measured evidence on a consumer laptop.} On a prospective 4,000-question test, CG-DIS cuts measured GPU-board energy by 40.8\% relative to always-7B and is 2.4--3.6 points more accurate than prompt routers at a calibration-matched budget.
\end{enumerate}

\section{Related Work}\label{sec:related}
\subsection{LLM Routing and Cascades}
Routers choose a model before inference: RouteLLM learns from preference data~\cite{routellm}, Hybrid LLM trains a difficulty classifier for edge--cloud routing~\cite{hybridllm}, UniRoute represents models by their errors on representative prompts~\cite{uniroute}, and GreenServ trades accuracy against energy with a bandit on a server~\cite{greenserv}. HW-Router routes queries in multi-GPU serving from hardware and load signals~\cite{hwrouter}, and STREAM picks local, HPC or cloud tiers with an LLM judge~\cite{stream}; CG-DIS instead uses the answering model's own confidence on one laptop. LLMRouterBench found that most routers collapse to similar performance~\cite{llmrouterbench}.

Cascades decide after a model has answered. FrugalGPT queries cloud APIs in sequence and stops when a learned scorer accepts the answer~\cite{frugalgpt}, and CE-CoLLM uses early-exit confidence to request cloud support~\cite{cecollm}. Deferring on the small model's maximum softmax probability, rooted in selective classification~\cite{geifman2017}, is a standard cascade rule: Jitkrittum \emph{et al.} analysed when it suffices~\cite{jitkrittum2023}, Gupta \emph{et al.} extended it to token-level uncertainty in language models~\cite{gupta2024}, Gatekeeper tunes the small model's confidence for deferral~\cite{gatekeeper}, conformal calibration gives the threshold distribution-free accuracy guarantees~\cite{conformalcascade}, and recent work studies confidence-based small-to-large routing across tasks and languages~\cite{whopays}; a 2026 survey covers both families~\cite{routingsurvey}. Our contribution is not the deferral rule but its measured behaviour on a consumer device, against prompt routers and matched-random controls, together with an energy model and a hardware controller.

\subsection{On-Device Inference and Energy}
Work in this journal has studied resource-aware quantization~\cite{pang2026quant}, large-model frameworks for consumer IoT~\cite{rehman2025lems}, and cloud--edge inference~\cite{wang2025cloudedge}; inference energy has been characterised on server GPUs with NVML~\cite{fernandez2025}. CG-DIS instead selects between two models resident on one laptop GPU and measures board energy (Table~\ref{tab:related}).

\begin{table}[!t]
\caption{Comparison With Representative Routing and Cascade Systems}
\label{tab:related}
\centering
\footnotesize
\setlength{\tabcolsep}{1.8pt}
\resizebox{\columnwidth}{!}{%
\begin{tabular}{@{}lccccc@{}}
\toprule
System & Decision & \makecell{Extra\\model} & Platform & \makecell{Energy} & \makecell{Battery/\\thermal} \\
\midrule
FrugalGPT~\cite{frugalgpt} & after answer & scorer & cloud & cost only & no \\
Confidence cascades~\cite{jitkrittum2023,gupta2024} & after answer & none & server & cost only & no \\
RouteLLM~\cite{routellm} & from prompt & router & server & cost only & no \\
Hybrid LLM~\cite{hybridllm} & from prompt & router & edge/cloud & cost only & no \\
UniRoute~\cite{uniroute} & from prompt & router & server & cost only & no \\
GreenServ~\cite{greenserv} & from prompt & bandit & server & measured & no \\
CE-CoLLM~\cite{cecollm} & early exit & exits & edge/cloud & not reported & no \\
\textbf{CG-DIS} & \textbf{after answer} & \textbf{none} & \textbf{laptop} & \textbf{measured} & \textbf{yes}$^\ast$ \\
\bottomrule
\end{tabular}}
\par\smallskip\parbox{\columnwidth}{\scriptsize $^\ast$Controller evaluated on battery power with a prompt router inside it (Section~\ref{sec:battery}).}
\end{table}

\section{CG-DIS Design}\label{sec:design}
\subsection{System Model and Problem Formulation}
A device holds a small model $\Ms$ and a large model $\Ml$ of the same family. Each request $x$ is a question with $K$ answer options. Let $c_{\mathrm{s}}(x),c_{\mathrm{l}}(x)\in\{0,1\}$ indicate whether each model answers correctly, and let $\es$ and $\el$ be the mean energy per request of each model. A policy $\pi$ maps each request to the model whose answer is returned. Over $N$ requests its accuracy and energy are
\begin{equation}
A(\pi)=\frac1N\sum_{i=1}^{N}c_{\pi(x_i)}(x_i),\qquad E(\pi)=\frac1N\sum_{i=1}^{N}e_{\pi}(x_i),
\end{equation}
where $e_\pi(x)$ is all energy spent on $x$, including any routing computation. The design goal is
\begin{equation}
\min_{\pi}\;E(\pi)\quad\text{s.t.}\quad A(\Ml)-A(\pi)\le\delta ,
\label{eq:problem}
\end{equation}
with $\delta$ the accuracy loss the device maker accepts. Prompt routers must choose $\pi(x)$ from $x$ alone. CG-DIS chooses after observing $\Ms$'s answer.

\subsection{Confidence Gate}
$\Ms$ scores the next token for each option label. With option logits $z_1,\dots,z_K$, the gate signal is the probability of the chosen option,
\begin{equation}
p(x)=\max_{k}\frac{\exp z_k}{\sum_{j=1}^{K}\exp z_j},
\label{eq:conf}
\end{equation}
and the policy is
\begin{equation}
\pi_\tau(x)=\begin{cases}\Ms, & p(x)\ge\tau,\\ \Ml, & p(x)<\tau.\end{cases}
\label{eq:gate}
\end{equation}
The logits in~\eqref{eq:conf} come from the forward pass that answers the question, so the gate itself is one softmax over $K$ values and loads no encoder, classifier or extra model.

\textit{Accuracy decomposition.} Let $\mathcal{E}_\tau=\{x:p(x)<\tau\}$ be the escalated set, with escalation rate $\rho=|\mathcal{E}_\tau|/N$, and let $\Delta(x)=c_{\mathrm{l}}(x)-c_{\mathrm{s}}(x)\in\{-1,0,1\}$ be the gain of escalating $x$. Then
\begin{equation}
A(\pi_\tau)=A(\Ms)+\frac1N\sum_{x\in\mathcal{E}_\tau}\Delta(x)=A(\Ms)+\frac{F_\tau-H_\tau}{N},
\label{eq:decomp}
\end{equation}
where $F_\tau$ counts \emph{fixes} (escalated, only $\Ml$ correct) and $H_\tau$ counts \emph{harms} (escalated, only $\Ms$ correct). We report the escalation precision $P_\tau=F_\tau/|\mathcal{E}_\tau|$ alongside accuracy. Equation~\eqref{eq:decomp} turns routing at a fixed budget into a ranking problem.

\begin{proposition}\label{prop:opt}
Among policies that escalate $\rho N$ requests, accuracy is maximised by escalating the requests with the largest $\Delta(x)$, so $A(\pi)\le A(\Ms)+\min(\rho N,F_{\mathrm{all}})/N$, where $F_{\mathrm{all}}$ is the number of questions only $\Ml$ answers. A policy that observes only a signal $u(x)$ maximises expected accuracy by escalating the requests with the largest $\bar\Delta(u)=\mathbb{E}[\Delta\mid u]$; a threshold that escalates low $u$ is optimal at every budget if $\bar\Delta(u)$ is non-increasing in $u$ (and only if, up to sets of zero probability).
\end{proposition}

The proof is in Appendix~\ref{app:analysis}. For the gate, $u=p(x)$: on FS-5, $\bar\Delta(p)$ falls from 0.17--0.28 in the four least confident deciles to 0.00--0.03 in the four most confident, and $\tau$ lies at the boundary between the fourth and fifth deciles (Appendix~\ref{app:gate}), so a threshold on $p$ is close to the best a scalar signal can do. For a prompt score $s(x)$, $\bar\Delta(s)$ is nearly flat (Section~\ref{sec:evidence}). Since any increasing recalibration of $p$ gives the same policies, the gate needs a good ranking, not calibrated probabilities.

\textit{Gate calibration.} On a calibration set and a grid $\mathcal{T}$, CG-DIS chooses the smallest $\tau$, which keeps the most requests on $\Ms$, that meets the quality target:
\begin{equation}
\tau^\star=\min\bigl\{\tau\in\mathcal{T}:\hat A_{\mathrm{cal}}(\Ml)-\hat A_{\mathrm{cal}}(\pi_\tau)\le\delta\bigr\}.
\label{eq:calib}
\end{equation}
We set $\delta=1$ percentage point and selected $\tau^\star=0.98796$ once, on 2,880 MMLU development and calibration questions. The value was then frozen and used on all other test sets without retuning.

\begin{figure*}[t]
\centering
\includegraphics[width=0.80\textwidth]{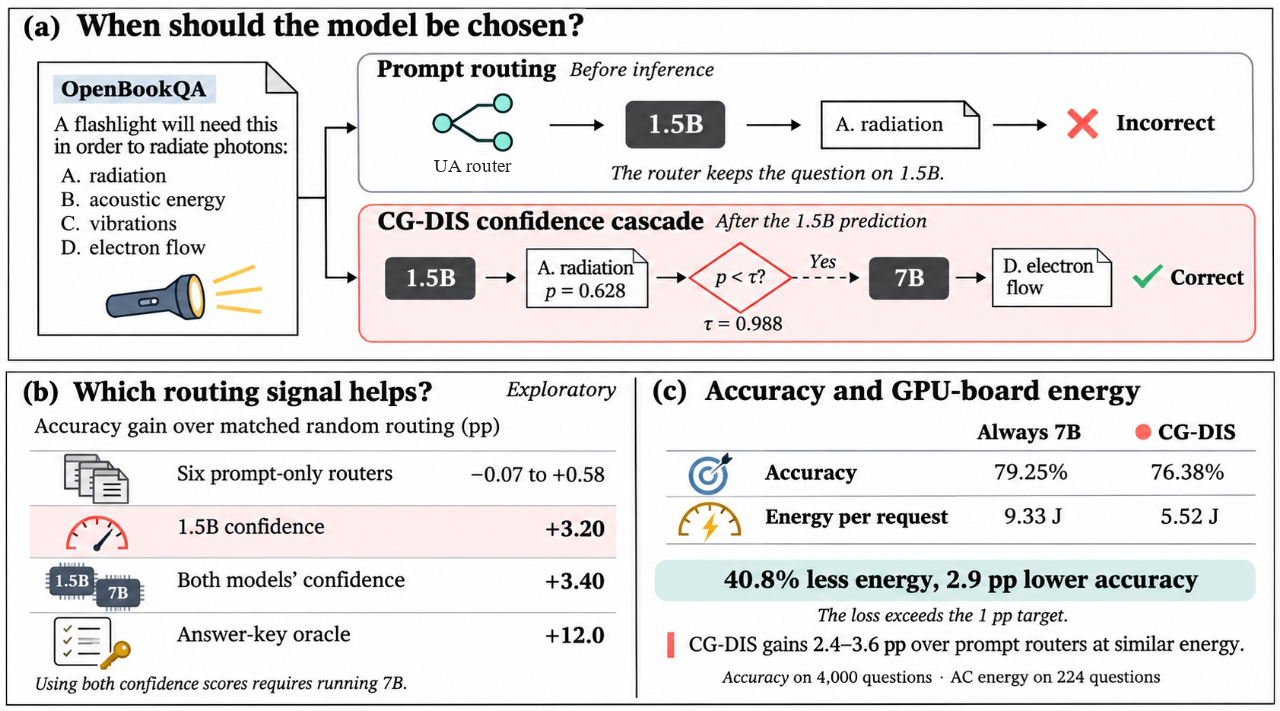}
\caption{Why answer first. (a) A real FS-5 question: the prompt router keeps it on 1.5B, which answers wrongly; CG-DIS sees $p=0.628<\tau$, escalates, and 7B answers correctly. (b) Gain over random routing at the same budget within each FS-5 source (exploratory analysis of previously scored data): the small model's confidence reaches 94\% of the gain of a router that also sees the 7B model's confidence. (c) Accuracy and measured GPU-board energy of CG-DIS and always-7B on FS-5.}
\label{fig:concept}
\end{figure*}

\subsection{Energy and Latency Model}\label{sec:energymodel}
Every request runs $\Ms$, and a fraction $\rho$ also runs $\Ml$. With gate cost $e_g$,
\begin{equation}
E(\pi_\tau)=\es+\rho\,\el+e_g ,\qquad e_g\approx 0 .
\label{eq:energy}
\end{equation}
Relative to always using $\Ml$, the saving is
\begin{equation}
S(\tau)=1-\frac{E(\pi_\tau)}{\el}=(1-\rho)-\kappa,\qquad \kappa=\frac{\es}{\el},
\label{eq:saving}
\end{equation}
so gating saves energy if and only if
\begin{equation}
1-\rho>\kappa .
\label{eq:breakeven}
\end{equation}
A device maker can check this from two measurements before deployment. On our laptop $\kappa=2.04/9.33=0.218$ (95\% interval over the seven AC blocks $[0.183,0.256]$). In the AC run the gate escalated 86 of 224 requests ($\rho=0.384$), so~\eqref{eq:energy} predicts $E=5.62$\,J and~\eqref{eq:saving} predicts $S=39.8\%$; the measured values were 5.52\,J and 40.8\% $[34.5,46.9]$. The two-number model is within 1.7\% of the measured energy.

A prompt router with encoder cost $e_r$ spends $E_{\mathrm{PR}}=(1-\rho)\es+\rho\el+e_r$. The difference
\begin{equation}
E(\pi_\tau)-E_{\mathrm{PR}}=\rho\,\es-e_r
\label{eq:diff}
\end{equation}
is the price of answering first; at our operating point $\rho\es=0.81$\,J, partly offset by the encoder, and the measured energies of CG-DIS, the UA router and RouteLLM-BERT lay within 2.3\% of one another. Latency has the same form: with per-model latencies $l_{\mathrm{s}},l_{\mathrm{l}}$, the mean $l_{\mathrm{s}}+\rho\,l_{\mathrm{l}}$ is below always-$\Ml$ iff $1-\rho>l_{\mathrm{s}}/l_{\mathrm{l}}$, while the tail is set by escalated requests.

\subsection{Battery- and Thermal-Aware Graded Controller}\label{sec:controller}
A common hardware-aware design combines a prompt router with a fixed sensor threshold. Our representative of it, the hard-threshold (HT) rule, combines a thermal score $H(T)=\mathrm{clip}((80-T)/40,0,1)$ from GPU temperature $T$ and a battery score $B(c)$ from charge $c$, with $B=\max(0,(c-15)/30)$ below 30\%, $B=0.5+(c-30)/140$ from 30\% upward and $B=1$ on AC, into
\begin{equation}
\eta=0.55\,H(T)+0.45\,B(c),
\label{eq:eta}
\end{equation}
forces the small model whenever $\eta<0.4$, above 80\,$^\circ$C or below 15\% charge, and otherwise lets the prompt router decide; a missing reading defaults to $H=0.8$ or $B=1$. The weights and threshold are hand-set, as is usual for such rules, and we keep them fixed. For $15\le c<30$, solving $\eta=0.4$ gives the switching temperature
\begin{equation}
T^\star(c)=80-\frac{40}{0.55}\Bigl(0.4-0.45\,\frac{c-15}{30}\Bigr),\quad 15\le c<30 .
\label{eq:tstar}
\end{equation}
At $c=17\%$, $T^\star=53.1\,^\circ$C; at $c=16\%$, $T^\star=52.0\,^\circ$C. Since $\partial\eta/\partial T=-0.01375$ per $^\circ$C, a 1\,$^\circ$C fluctuation of an ordinary laptop GPU decides which model runs.

CG-DIS replaces the threshold with a latch $\ell_t$ that has hysteresis:
\begin{equation}
\ell_t=\begin{cases}1, & \text{on battery and } c_t\le 25\%,\\
0, & \text{on AC, or } c_t\ge 28\% \text{ for two fresh samples},\\
\ell_{t-1}, & \text{otherwise}.\end{cases}
\label{eq:latch}
\end{equation}
While $\ell_t=1$ the controller moves the request policy to a more economical operating point (for the gate, a lower $\tau_{\mathrm{eco}}$; for a prompt router, a larger share kept on $\Ms$). Two guards act regardless of charge: $T\ge 65\,^\circ$C forces $\Ms$ and $T\ge78\,^\circ$C stops inference, and a missing or stale ($>2$\,s) reading also forces $\Ms$. The guards belong to the battery controller; the AC results of Section~\ref{sec:results} are for the gate without them (Section~\ref{sec:battery}). Below 65\,$^\circ$C temperature never decides between the models, and the 3-point hysteresis band makes the latch immune to percent-step gauge noise (Appendix~\ref{app:analysis}). Algorithm~\ref{alg:cgdis} gives the request path in the guard order of our implementation.

\begin{algorithm}[!t]
\caption{CG-DIS Request Handling (Lines 2 and 7: Battery Controller Only)}\label{alg:cgdis}
\footnotesize
\begin{algorithmic}[1]
\Require question $x$; thresholds $\tau,\tau_{\mathrm{eco}}$; latch $\ell$
\State read GPU temperature $T$, charge $c$, power source
\If{$T\ge78\,^\circ$C} stop inference \EndIf
\State update $\ell$ by~\eqref{eq:latch}; $\tau'\gets\tau_{\mathrm{eco}}$ if $\ell=1$ else $\tau$
\State $z\gets$ option logits of $\Ms(x)$ \Comment{answering pass}
\State $a\gets\arg\max_k z_k$;\ \ $p\gets\max_k\mathrm{softmax}(z)_k$
\If{$T\ge65\,^\circ$C \textbf{or} $p\ge\tau'$} \Return $a$ \Comment{keep}
\Else\ \Return answer of $\Ml(x)$ \Comment{escalate}
\EndIf
\end{algorithmic}
\end{algorithm}

\subsection{Implementation}\label{sec:impl}
CG-DIS runs on Windows~11 with llama.cpp~\cite{llamacpp} through llama-cpp-python 0.3.19 and its Vulkan backend. Both Qwen2.5-Instruct models~\cite{qwen25} use Q4\_K\_M quantization, a 2,048-token context and full GPU offload, and stay resident, so escalation requires no model load. Answers are scored by next-token option logits without sampling. The weights occupy 1.04\,GiB (1.5B) and 4.36\,GiB (7B), 5.40\,GiB of the GPU's 7.96\,GiB. With both models resident, NVML reported 7.02--7.58\,GiB in use on the whole device (including the display) during the AC run; loading and warming both models took about 25\,s once at start-up.

\begin{figure*}[t]
\centering
\includegraphics[width=\textwidth]{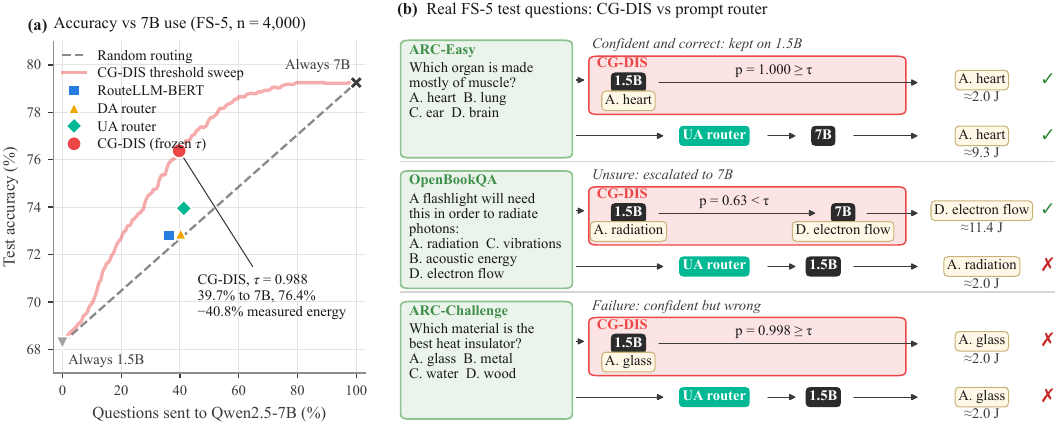}
\caption{(a) Accuracy against the share of FS-5 questions sent to Qwen2.5-7B. The filled red point is CG-DIS at its frozen gate; the curve sweeps the gate on the test set for illustration only. Prompt routers lie near the random line. (b) Three real test questions. CG-DIS keeps a confident correct answer on 1.5B (2.0\,J) where the UA router spends 9.3\,J on 7B, and escalates an unsure wrong answer that the UA router keeps. When the 1.5B model is confident but wrong, neither policy recovers. Energies are the measured mean per-request costs (1.5B 2.04\,J, 7B 9.33\,J; an escalated request pays both).}
\label{fig:examples}
\end{figure*}

\section{Experimental Setup}\label{sec:setup}
\subsection{Platform and Benchmarks}
All experiments ran on one laptop with an NVIDIA GeForce RTX 5060 Laptop GPU (8,151\,MiB); the prompt routers use the all-MiniLM-L6-v2 encoder on the CPU~\cite{sbert}, and RouteLLM-BERT runs locally from its published checkpoint~\cite{routellm}. The main test is a five-source suite (FS-5) with the 1.5B/7B pair: 800 development and calibration questions and 4,000 test questions from ARC-Challenge and ARC-Easy~\cite{arc}, OpenBookQA~\cite{obqa}, CommonsenseQA~\cite{csqa} and single-answer MedMCQA~\cite{medmcqa}, sampled by source-stratified, outcome-blind allocation and screened for overlap with the data of our preliminary tests. None of these benchmarks was used to select $\tau$, so FS-5 is the prospective test of CG-DIS. Two preliminary tests of prompt routing give context: MMLU-Pro~\cite{mmlupro} with a 1.5B/3B pair (1,200 test questions) and MMLU~\cite{mmlu} with 1.5B/7B (4,330), whose test set had been scored in our preliminary test of the UA router; $\tau$ was fitted on MMLU development and calibration data only.

\subsection{Protocol and Baselines}
Every router was fitted on development data, calibrated on a separate split, frozen with a file hash and scored once on its test set. Baselines are always-1.5B, always-7B, a random router that sends exactly as many requests to 7B as CG-DIS, a difficulty-anchor (DA) router, which scores a prompt by its embedding similarity to ``hard'' and ``easy'' anchor prompts, a utility-anchor (UA) router, whose anchors are fitted to the questions where 7B helps, and RouteLLM-BERT. The DA router and the HT rule (Section~\ref{sec:controller}) represent the two common designs that CG-DIS replaces: routing from prompt similarity and switching on a fixed sensor threshold. The prompt routers were calibrated to keep as many calibration questions on 1.5B as CG-DIS (243 of 400).

\subsection{Energy Measurement and Statistics}
GPU-board power was sampled through NVML at about 4\,Hz and integrated over each block, including routing and model transitions. On AC, seven disjoint blocks of 32 FS-5 questions were run under all seven policies in rotated order (224 requests per policy). On battery, four policies answered the same 16 prompts twice per discharge in ABBA/BAAB order, over five separately recharged discharges admitted at 20\% charge and scored at 16--18\%, with a 15\% floor and a 78\,$^\circ$C stop. Host CPU energy is not included, which favours the prompt routers, whose encoders run on the CPU. Accuracy differences use paired, source-stratified bootstrap intervals and exact McNemar tests~\cite{mcnemar} with Holm adjustment~\cite{holm}; Appendix~\ref{app:stats} gives the formulas.

\begin{table*}[t]
\caption{Main Results on the FS-5 Test (4,000 Questions; Energy From 224 Live Requests per Policy on AC)}
\label{tab:main}
\centering
\footnotesize
\setlength{\tabcolsep}{4.2pt}
\begin{tabular}{@{}lrrcrrrrr@{}}
\toprule
Policy & \makecell{7B\\calls} & \makecell{Accuracy\\(\%)} & \makecell{CG-DIS advantage\\(pp) [95\% CI]} & \makecell{$p$\\(McNemar)} & \makecell{Live\\correct} & \makecell{Energy\\(J/request)} & \makecell{Saving\\vs 7B} & \makecell{$\mu$ (J per extra\\correct answer)} \\
\midrule
Always-7B & 4,000 & 79.25 & $-2.88$ [$-3.62$, $-2.10$] & $1.9\times10^{-13}$ & 166/224 & $9.33\pm0.83$ & --- & 66.4 \\
Always-1.5B & 0 & 68.28 & $+8.10$ [$+6.90$, $+9.33$] & $1.2\times10^{-39}$ & 149/224 & $2.04\pm0.31$ & 78.2\% & --- \\
Random, same budget & 1,589 & 72.90 & $+3.48$ [$+2.40$, $+4.55$] & $1.7\times10^{-10}$ & 158/224 & $5.48\pm0.84$ & 41.3\% & 74.4 \\
DA router & 1,611 & 72.88 & $+3.50$ [$+2.38$, $+4.63$] & $1.5\times10^{-9}$\,$^\dagger$ & 156/224 & $4.93\pm0.96$ & 47.1\% & 62.9 \\
UA router & 1,652 & 73.95 & $+2.43$ [$+1.50$, $+3.35$] & $3.7\times10^{-7}$\,$^\dagger$ & 157/224 & $5.48\pm0.71$ & 41.3\% & 60.6 \\
RouteLLM-BERT & 1,455 & 72.80 & $+3.57$ [$+2.53$, $+4.62$] & $4.2\times10^{-11}$\,$^\dagger$ & 156/224 & $5.60\pm1.00$ & 39.9\% & 78.9 \\
\rowcolor{red!8}\textbf{CG-DIS} & \textbf{1,589} & \textbf{76.38} & --- & --- & \textbf{163/224} & $\mathbf{5.52\pm0.72}$ & \textbf{40.8\%} & \textbf{43.0} \\
\midrule
Oracle (answer key) & --- & 84.75 & \multicolumn{6}{l}{offline upper bound, not deployable} \\
\bottomrule
\end{tabular}
\par\smallskip\parbox{\textwidth}{\scriptsize CG-DIS advantage: CG-DIS accuracy minus the policy's, paired over the same 4,000 questions. $^\dagger$Holm-adjusted. Live correct: answers in the 224-request energy run. Energy: mean $\pm$ 95\% $t$-interval over 7 blocks. $\mu$: Eq.~\eqref{eq:mu}, accuracy from the 4,000-question test and energy from the AC run.}
\end{table*}

\section{Limitations of Prompt-Based Routing}\label{sec:evidence}
Before building CG-DIS we tested prompt routing, including difficulty- and utility-anchored routers, with each router frozen before its test set was scored once (Table~\ref{tab:prompt}). In the two tests where a prompt router was the primary policy, it did not beat a random router with the same budget (best: the UA router on MMLU, $+0.32$\pp{} $[-0.35,+0.99]$). On FS-5, with random routing matched inside each source, the UA router gained $+0.46$\pp{} against $+3.20$\pp{} for the gate.

\begin{table}[!b]
\caption{Gain Over a Random Router With the Same Budget}
\label{tab:prompt}
\centering
\footnotesize
\setlength{\tabcolsep}{2.5pt}
\resizebox{\columnwidth}{!}{%
\begin{tabular}{@{}lllr@{}}
\toprule
Test ($n$) & Pair & Policy & Gain (pp) [95\% CI] \\
\midrule
MMLU-Pro (1,200) & 1.5B/3B & DA router (linear) & $-0.58$ [$-2.08$, $+1.00$] \\
 & & DA router & $-0.08$ [$-1.75$, $+1.58$] \\
MMLU (4,330) & 1.5B/7B & UA router & $+0.32$ [$-0.35$, $+0.99$] \\
 & & \textbf{CG-DIS} & $\mathbf{+3.88}$ [$+3.22$, $+4.56$] \\
FS-5 (4,000) & 1.5B/7B & UA router$^\ast$ & $+0.46$ [$+0.05$, $+0.87$] \\
 & & \textbf{CG-DIS}$^\ast$ & $\mathbf{+3.20}$ [$+2.48$, $+3.89$] \\
 & & \textbf{CG-DIS} & $\mathbf{+3.48}$ [$+2.40$, $+4.55$] \\
\bottomrule
\end{tabular}}
\par\smallskip\parbox{\columnwidth}{\scriptsize $^\ast$Random routing matched inside each FS-5 source.}
\end{table}

An exploratory analysis of the same data explains why (Fig.~\ref{fig:concept}(b), Appendix~\ref{app:ceiling}). Six prompt-only routers gained at most $+0.6$ and $+0.3$\pp{} over random routing within source on FS-5 and MMLU. Their larger pooled gains (up to $+1.3$\pp) matched what the source label alone achieves ($+1.04$ and $+0.92$\pp): they recognise the dataset, not the difficulty of the question. The UA router, for example, kept 7.6\% of MedMCQA questions on 1.5B but 94--96\% of ARC questions, and within each source its score separated the questions only 7B answers correctly from the rest with an AUROC of 0.45--0.57, close to chance; the gate signal reached 0.60--0.86. The small model's confidence gained $+3.20$\pp{} on FS-5 and $+3.10$\pp{} on MMLU, 94\% and 82\% of the gain of a non-deployable router that also sees the 7B model's confidence.

\section{CG-DIS Results}\label{sec:results}
\subsection{Accuracy and Measured Energy}
Table~\ref{tab:main} gives the main results on the 4,000 FS-5 test questions. CG-DIS answered 60.3\% of requests with the 1.5B model alone and reached 76.38\% accuracy, $+8.10$\pp{} over always-1.5B. It closed 74\% of the 10.98-point gap between the two models with 40.8\% less measured GPU-board energy than always-7B (5.52 versus 9.33\,J per request, lower in all seven paired blocks), and in the live energy run it answered 163 of 224 requests correctly against 166 for always-7B. Fig.~\ref{fig:examples}(a) places all policies on the accuracy--usage curve.

At similar energy the prompt routers were less accurate. CG-DIS was $+2.43$\pp{} more accurate than the UA router, $+3.50$\pp{} than the DA router and $+3.57$\pp{} than RouteLLM-BERT, all with Holm-adjusted $p<10^{-6}$, and $+3.48$\pp{} more accurate than random routing with exactly the same number of 7B calls ($p=1.7\times10^{-10}$). The prompt routers were matched to CG-DIS on the calibration split; on the test set they made 1,455--1,652 7B calls against 1,589, and this difference does not explain their lower accuracy, because their gain per 7B call was close to random (Table~\ref{tab:escalation}). The energies of CG-DIS, the UA router, RouteLLM-BERT and random routing lay within 2.3\% of one another; the DA router used 11\% less energy but was 3.5\pp{} less accurate.

\begin{figure*}[t]
\centering
\begin{minipage}[t]{273pt}\vspace{0pt}\centering\includegraphics[scale=1.0]{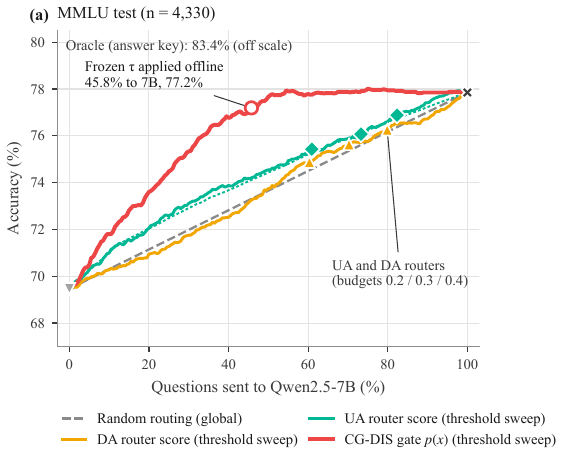}\end{minipage}\hspace{28pt}%
\begin{minipage}[t]{163pt}\vspace{0pt}\centering\includegraphics[scale=1.0]{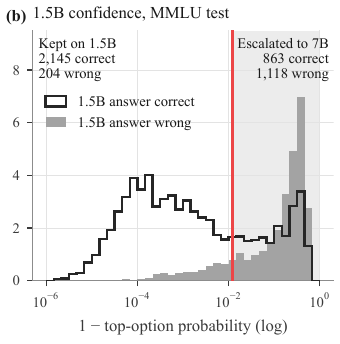}\end{minipage}
\caption{Transfer of the frozen gate to the MMLU test ($n=4{,}330$). (a) Accuracy against the share of questions sent to 7B; the dotted line is random routing matched to the UA router within each subject. (b) 1.5B confidence of correct and wrong answers; requests left of the red line stay on 1.5B.}
\label{fig:mmlu}
\end{figure*}

\textit{Energy per correct answer.} To compare policies with one number, we use the marginal energy per additional correct answer relative to always-$\Ms$,
\begin{equation}
\mu(\pi)=\frac{E(\pi)-E(\Ms)}{A(\pi)-A(\Ms)} .
\label{eq:mu}
\end{equation}
CG-DIS spends 43.0\,J per additional correct answer, against 60.6--78.9\,J for the prompt routers and random routing and 66.4\,J for always-$\Ml$ (Table~\ref{tab:main}). Going from CG-DIS to always-$\Ml$ costs 132.4\,J per remaining correct answer, three times CG-DIS's rate.

\textit{Accuracy target.} The escalation budget transferred from MMLU without retuning (54.3\% kept on MMLU, 60.3\% on FS-5), but the 1-point target did not: the loss against always-7B was 0.67\pp{} on MMLU and 2.88\pp{} $[2.10,3.62]$ on FS-5, concentrated where the 1.5B model is confident but wrong (Fig.~\ref{fig:examples}(b)). Appendix~\ref{app:threshold} shows that even in-domain calibration would have missed it, and that certifying a 1-point loss from 400 calibration questions would remove the energy saving; a guaranteed quality level needs more calibration data~\cite{conformalcascade,ltt}.

\subsection{Escalation Quality: Why the Gate Wins}
Of the 4,000 questions, 659 are answered correctly only by 7B and 220 only by 1.5B. CG-DIS sent 477 of the 659 (72.4\%) to 7B with 39.7\% of the 7B calls (Table~\ref{tab:escalation}); random routing at the same budget found 270. Its escalation precision was 30.0\%, against 17.0\% for random and 15.1--22.1\% for the prompt routers, and each of its 7B calls added 1.5--1.8 times as many correct answers as a call by any other policy. As Proposition~\ref{prop:opt} predicts, the difference comes from ranking: $p(x)$ separates correct from wrong 1.5B answers with an AUROC of 0.819 and identifies the questions only 7B answers correctly with an AUROC of 0.756, against 0.60 for the UA router's score. The top-two margin and the entropy of the option distribution give the same accuracy (Appendix~\ref{app:gate}).

\begin{table}[!t]
\caption{Where the 7B Calls Go (FS-5, 659 Questions Only 7B Answers Correctly)}
\label{tab:escalation}
\centering
\footnotesize
\setlength{\tabcolsep}{3.2pt}
\resizebox{\columnwidth}{!}{%
\begin{tabular}{@{}lrrrrr@{}}
\toprule
Policy & \makecell{7B\\calls} & Fixes & Harms & \makecell{Precision\\$F/|\mathcal{E}|$} & \makecell{Net gain per\\100 calls} \\
\midrule
Random & 1,589 & 270 & 85 & 17.0\% & 11.6 \\
DA router & 1,611 & 244 & 60 & 15.1\% & 11.4 \\
UA router & 1,652 & 365 & 138 & 22.1\% & 13.7 \\
RouteLLM-BERT & 1,455 & 268 & 87 & 18.4\% & 12.4 \\
\rowcolor{red!8}\textbf{CG-DIS} & \textbf{1,589} & \textbf{477} & 153 & \textbf{30.0\%} & \textbf{20.4} \\
\bottomrule
\end{tabular}}
\par\smallskip\parbox{\columnwidth}{\scriptsize Fix: only 7B correct, sent to 7B. Harm: only 1.5B correct, sent to 7B. Net gain per 100 calls $=100(F-H)/|\mathcal{E}|$.}
\end{table}

\subsection{Transfer Across Benchmarks}
On the 4,330 MMLU test questions, which were not used to fit $\tau$, the gate's threshold sweep lies above the UA and DA router sweeps at every budget (Fig.~\ref{fig:mmlu}(a)). At the frozen $\tau$, CG-DIS sent 45.8\% of requests to 7B at 77.2\% accuracy, $+3.88$\pp{} $[+3.22,+4.56]$ above random at the same budget, and escalated 84.6\% of the wrong 1.5B answers (Fig.~\ref{fig:mmlu}(b)). On FS-5 it beat random routing at the same per-source budget in every source, by $+1.7$ to $+5.3$\pp, and its kept share ranged from 31.1\% on MedMCQA, where the 1.5B model is weakest, to 82.6\% on ARC-Easy, where it is strongest (Table~\ref{tab:source}).

\begin{table}[!t]
\caption{FS-5 Results by Source (Accuracy in \%)}
\label{tab:source}
\centering
\footnotesize
\setlength{\tabcolsep}{2pt}
\resizebox{\columnwidth}{!}{%
\begin{tabular}{@{}lrrrrrrrrr@{}}
\toprule
 & & & & & & & & \multicolumn{2}{c}{AUROC, only 7B} \\
\cmidrule(l){9-10}
Source & $n$ & 1.5B & 7B & CG-DIS & \makecell{vs\\rand.} & Kept & AUROC$_c$ & Gate & UA \\
\midrule
ARC-Easy & 1,175 & 90.47 & 95.74 & 94.64 & $\mathbf{+3.25}$ & 82.6\% & 0.877 & \textbf{0.862} & 0.533 \\
ARC-Chall. & 580 & 74.83 & 90.52 & 84.66 & $\mathbf{+5.26}$ & 70.9\% & 0.815 & \textbf{0.788} & 0.542 \\
CSQA & 615 & 70.89 & 81.30 & 78.21 & $\mathbf{+4.20}$ & 70.1\% & 0.769 & \textbf{0.787} & 0.571 \\
OpenBookQA & 247 & 71.66 & 86.23 & 80.16 & $\mathbf{+3.84}$ & 68.0\% & 0.795 & \textbf{0.766} & 0.449 \\
MedMCQA & 1,383 & 44.90 & 58.35 & 55.89 & $\mathbf{+1.72}$ & 31.1\% & 0.672 & \textbf{0.597} & 0.504 \\
\midrule
All & 4,000 & 68.28 & 79.25 & 76.38 & $\mathbf{+3.48}$ & 60.3\% & 0.819 & \textbf{0.756} & 0.604 \\
\bottomrule
\end{tabular}}
\par\smallskip\parbox{\columnwidth}{\scriptsize vs rand.: gain over random routing with CG-DIS's per-source budget. AUROC$_c$: gate AUROC for 1.5B correctness. Last two columns: AUROC for the questions only 7B answers correctly. Bold: CG-DIS's gain and the gate's AUROC, which exceeds the UA router's in every source.}
\end{table}

\subsection{Latency and Overhead}
Measured end to end in the AC run (block time over 32 requests, including routing, logging and second calls), CG-DIS took 112.9\,ms per request against 205.1\,ms for always-7B ($-45\%$) and 102.8--137.4\,ms for the prompt routers, whose encoder alone cost 7.9--26.4\,ms on our CPU (Appendix~\ref{app:stats}); the gate adds one softmax over $K=4$ values. Forward times on MMLU show the predicted distribution: a median of 30.9 against 87.2\,ms, with escalated requests (133.4\,ms) setting the 95th percentile, 169.1 against 149.2\,ms.

\section{Battery and Thermal Operation}\label{sec:battery}
The battery experiment isolates the controller: the request policy inside it was the UA router, which keeps 30\% of requests on 1.5B instead of 20\% while the latch is engaged.

Table~\ref{tab:battery} reports the five discharges. The graded controller used 27.0\% less board energy per request than always-7B (95\% CI $-0.5$ to $46.3$; five discharges are too few to establish the pooled saving) while answering 124 of 160 questions correctly against 126 for always-7B. On the second pass of each discharge, with the GPU warm, the saving was 25.8\% $[20.4, 32.1]$ and positive in all five discharges (Appendix~\ref{app:battery}). The HT rule~\eqref{eq:eta} saved more energy only by collapsing onto the small model: it lost 6.9\pp{} of accuracy (115 of 160), close to always-1.5B (112 of 160).

The HT rule also showed the brittleness predicted by~\eqref{eq:tstar}: acting in practice as a hardware-only policy, it forced 1.5B on 149 of 160 requests, sending none to 7B in four discharges and 11 of 32 in the fifth, when the GPU ran about 1\,$^\circ$C cooler (Appendix~\ref{app:battery}). The latch depends on charge, not temperature, so such a change cannot flip its decision.

\textit{Paths exercised.} On battery, the latch engaged for all 160 graded requests and the HT rule's low-efficiency and prompt-router paths ran. Not exercised were the latch release (Appendix~\ref{app:analysis}), the HT rule's 15\% override, since the 15\% floor ended every run first, and the temperature guards: request temperatures on battery were 51.7--56.8\,$^\circ$C. On AC the GPU reached 70.3\,$^\circ$C, with 41\% of the NVML samples in the CG-DIS blocks at or above 65\,$^\circ$C; the AC run used the gate without guards, and on this laptop the 65\,$^\circ$C guard should sit above the AC operating range.

\begin{table}[!t]
\caption{Battery Operation (Five Discharges Admitted at 20\% Charge, 160 Answers per Policy)}
\label{tab:battery}
\centering
\footnotesize
\setlength{\tabcolsep}{3pt}
\resizebox{\columnwidth}{!}{%
\begin{tabular}{@{}lrrr@{}}
\toprule
Policy & J/req. & Saving vs 7B [95\% CI] & Correct \\
\midrule
Always-7B & 7.17 & --- & 126/160 \\
\rowcolor{violet!8}\textbf{Graded controller} & \textbf{5.23} & \textbf{27.0\%} [$-0.5$, $46.3$] & \textbf{124/160} \\
\quad warm GPU (second pass) & & 25.8\% [$20.4$, $32.1$] & \\
\quad battery gauge & & 26.3\% [$-12.7$, $50.5$] & \\
HT rule & 1.75 & 75.6\% [$62.4$, $83.1$] & 115/160 \\
Always-1.5B & 1.47 & 79.5\% [$73.1$, $84.1$] & 112/160 \\
\bottomrule
\end{tabular}}
\par\smallskip\parbox{\columnwidth}{\scriptsize J/req.: NVML GPU-board energy per request, mean over discharges.}
\end{table}

\section{Discussion}\label{sec:discussion}
\textit{Design rules for consumer devices.} First, decide after the small model answers: its confidence gained $+3.2$\pp{} over random routing within source, against at most $+0.6$\pp{} for any prompt-only router. Second, check~\eqref{eq:breakeven} before deployment: with $\kappa=0.22$ the gate saves energy whenever more than 22\% of requests stay on the small model. Third, do not let a noisy sensor cross a hard threshold: battery gauges report whole percentages and GPU temperatures move by a degree within seconds, so device control needs hysteresis.

\textit{Why it matters.} For a laptop assistant, 40.8\% less GPU energy per request at 2.9 points of accuracy, with requests answered 45\% faster end to end, is a deployable operating point at 43\,J per additional correct answer. The gate needs only a calibration set and no extra model, so it can be added to existing llama.cpp-based assistants.

\textit{Limitations.} The calibrated gate missed its 1-point target on FS-5; Appendix~\ref{app:threshold} shows that with a few hundred calibration questions a 1-point guarantee and a meaningful energy saving cannot be certified together. The measurements cover one laptop GPU, one model family and multiple-choice questions; energy is GPU-board energy, and the battery study used a prompt router inside the controller and did not reach its temperature guards, whose 65\,$^\circ$C setting is too low for this laptop on AC. Open-ended generation, multi-agent assistants, in which the information passed to the deciding model can itself mislead it~\cite{imel2026}, and joint battery evaluation of gate and controller are future work.

\section{Conclusion}\label{sec:conclusion}
CG-DIS lets the small model answer first and escalates only when its confidence is low. On a laptop GPU with Qwen2.5-1.5B and -7B, it reduced measured GPU-board energy by 40.8\% relative to always-7B, recovered 74\% of the large model's accuracy advantage, and beat prompt-based routers, including RouteLLM-BERT, by 2.4--3.6 percentage points at a calibration-matched budget. A graded controller with hysteresis removes the temperature-driven switching of a hard-threshold rule. Code, question identifiers, anchor sets, frozen thresholds, request logs and NVML samples will be released upon publication.

\section{AI Use Disclosure}
During the preparation of this manuscript, the authors used AI-based writing tools only to improve the clarity, grammar, and readability of the text. These tools were not used to design the study, run experiments, collect or analyse data, produce results, or draw conclusions. The authors reviewed and edited all AI-assisted text and take full responsibility for the content and accuracy of this publication.

\clearpage
\setcounter{dbltopnumber}{1}\renewcommand{\dbltopfraction}{0.9}\renewcommand{\dblfloatpagefraction}{0.85}
\appendices
\section{Proofs and Analysis}\label{app:analysis}
\begin{figure*}[!b]
\centering
\includegraphics[width=0.94\textwidth]{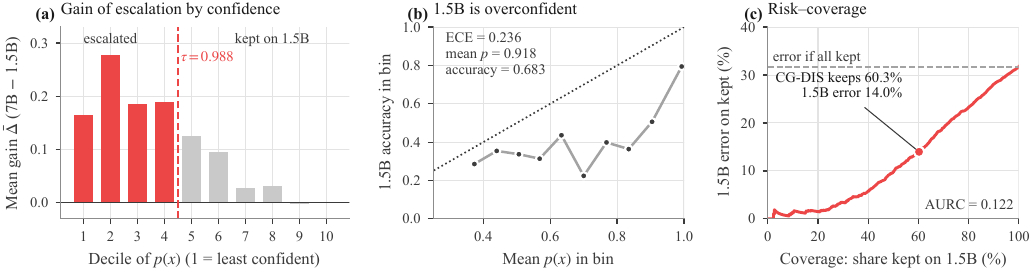}
\caption{The 1.5B confidence on the FS-5 test ($n=4{,}000$). (a) Mean gain of escalating a question, $\bar\Delta=\mathbb{E}[c_{\mathrm{l}}-c_{\mathrm{s}}]$, by decile of $p(x)$; red deciles are escalated by CG-DIS. (b) Reliability diagram (15 equal-width bins with at least 10 questions). (c) Risk--coverage curve when questions are kept on 1.5B in decreasing order of $p(x)$.}
\label{fig:gate}
\end{figure*}

\textit{Proof of Proposition~\ref{prop:opt}.} By~\eqref{eq:decomp}, any policy that escalates a set $\mathcal{E}$ with $|\mathcal{E}|=\rho N$ has $A(\pi)=A(\Ms)+\frac1N\sum_{x\in\mathcal{E}}\Delta(x)$. The sum of $\rho N$ terms taken from $\{\Delta(x)\}$ is largest when the largest terms are taken (rearrangement). At most $F_{\mathrm{all}}$ terms equal $+1$ and the rest are at most 0, which gives the bound. For a policy that sees only $u(x)$, the escalated set is a function of $u$, and by the tower rule $\mathbb{E}[\sum_{x\in\mathcal{E}}\Delta(x)]=\sum_{x\in\mathcal{E}}\bar\Delta(u(x))$; the same argument applied to $\bar\Delta(u)$ shows that escalating the largest $\bar\Delta(u)$ is optimal, and a threshold on $u$ does this at every budget when $\bar\Delta(u)$ is non-increasing; conversely, if $\bar\Delta$ increases on a set of $u$ values with positive probability, swapping requests across that set raises the expected sum at some budget. On FS-5, $F_{\mathrm{all}}=659$, so at CG-DIS's budget (1,589 escalations) the bound is $68.28+100\cdot659/4000=84.75\%$, the answer-key oracle of Table~\ref{tab:main}; CG-DIS reaches 76.38\%.

\textit{Gain over random routing.} Let $H_{\mathrm{all}}$ be the number of questions only $\Ms$ answers correctly. A random router that escalates the same fraction $\rho$ obtains $\rho F_{\mathrm{all}}$ fixes and $\rho H_{\mathrm{all}}$ harms in expectation, so
\begin{equation}
A(\pi_\tau)-\mathbb{E}\bigl[A(\pi_{\mathrm{rand}})\bigr]=\rho\left(\frac{F_\tau-H_\tau}{|\mathcal{E}_\tau|}-\frac{F_{\mathrm{all}}-H_{\mathrm{all}}}{N}\right).
\label{eq:gainrand}
\end{equation}
The budget only scales the gain; its sign is set by whether the net gain per escalated request exceeds the population value, which on FS-5 ($H_{\mathrm{all}}=220$) is 11.0 per 100 calls. The prompt routers reached 11.4--13.7 and CG-DIS 20.4 (Table~\ref{tab:escalation}). A router cannot beat random by spending more 7B calls; it must rank requests better.

\textit{Invariance to recalibration.} For any strictly increasing $g$, the policy with threshold $g(\tau)$ on $g(p)$ equals $\pi_\tau$ on $p$. Temperature scaling, isotonic regression and any other monotone recalibration therefore leave the set of achievable policies, and every result in Section~\ref{sec:results}, unchanged; they only relabel the threshold.

\textit{Break-even with overhead.} With a non-zero gate cost,~\eqref{eq:breakeven} becomes $1-\rho>\kappa+e_g/\el$; for CG-DIS $e_g$ is one softmax over $K$ values. From~\eqref{eq:diff}, at equal $\rho$ the gate is also cheaper than a prompt router whenever $e_r>\rho\,\es$.

\textit{Sensitivity of the HT rule.} Differentiating~\eqref{eq:tstar},
\begin{equation}
\frac{dT^\star}{dc}=\frac{40}{0.55}\cdot\frac{0.45}{30}=1.09\ ^\circ\mathrm{C}\ \text{per percent of charge}.
\label{eq:dtdc}
\end{equation}
One step of a whole-percent battery gauge moves the switching temperature by about 1\,$^\circ$C, the same order as the fluctuation of a laptop GPU between requests, so the decision of~\eqref{eq:eta} is set by sensor noise whenever the device operates near $T^\star(c)$.

\textit{Stability of the latch.} Suppose the device is on battery, the gauge error is bounded, $|\hat c_t-c_t|\le\epsilon$, and the true charge stays inside an interval of width $w$. If $w+2\epsilon<3$, the latch~\eqref{eq:latch} changes state at most once: engaging requires a reading $\hat c_t\le25\%$ and releasing requires readings $\hat c_t\ge28\%$, and both cannot occur while all readings lie within $w+2\epsilon<3$ points of one another. With whole-percent readings ($\epsilon\le0.5$) and a charge that drifts by less than two points, the controller cannot oscillate, whereas~\eqref{eq:eta} can switch on every request.

\section{The Gate Signal}\label{app:gate}

Fig.~\ref{fig:gate}(a) shows the mean gain of escalation $\bar\Delta(p)$ by decile of $p$ on the FS-5 test (400 questions per decile). It is 0.17, 0.28, 0.19 and 0.19 in the four least confident deciles, 0.13 and 0.10 in the next two, and 0.00--0.03 in the four most confident; $\tau=0.988$ falls at the boundary between the fourth and fifth deciles. The first decile gains less than the second because on the hardest questions 7B often fails too, which leaves a little headroom for a signal that also predicts the large model's failure.

\begin{figure*}[t]
\centering
\includegraphics[width=0.9\textwidth]{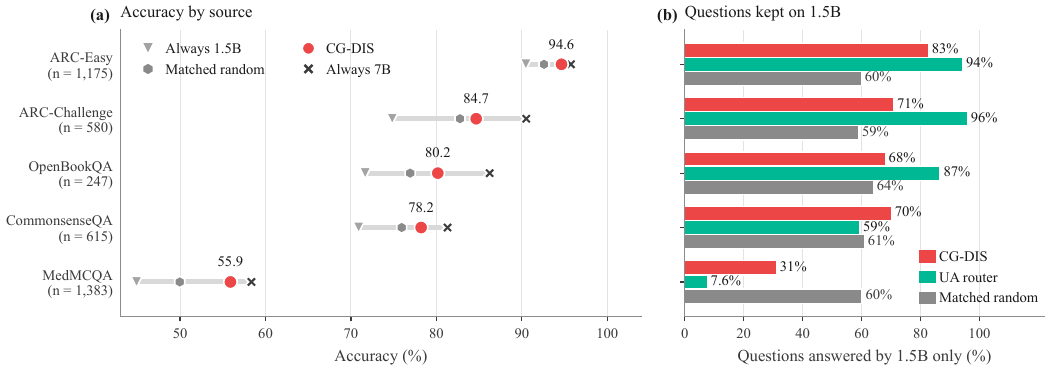}
\caption{FS-5 results by source. (a) Accuracy of always-1.5B, random routing with CG-DIS's budget, CG-DIS and always-7B. (b) Share of questions kept on 1.5B by CG-DIS, the UA router and random routing.}
\label{fig:source}
\end{figure*}

The 1.5B model is strongly overconfident (Fig.~\ref{fig:gate}(b) and Table~\ref{tab:calib}), which is why the selected threshold sits at 0.988 rather than near 0.5. Because only the ranking of $p$ matters (Appendix~\ref{app:analysis}), this does not affect the gate: the risk--coverage curve (Fig.~\ref{fig:gate}(c)) falls steadily, and at CG-DIS's coverage of 60.3\% the kept answers are 86.0\% correct, against 68.3\% for all answers.

\begin{table}[!tb]
\caption{Calibration of the 1.5B Confidence (FS-5 Test)}
\label{tab:calib}
\centering
\footnotesize
\begin{tabular}{@{}lr@{}}
\toprule
Quantity & Value \\
\midrule
Mean top-option probability $p$ & 0.918 \\
1.5B accuracy & 0.683 \\
Expected calibration error (15 bins) & 0.236 \\
Brier score & 0.241 \\
AUROC for 1.5B correctness & 0.819 \\
Area under the risk--coverage curve & 0.122 \\
Kept set: size / 1.5B accuracy / mean $p$ & 2,411 / 0.860 / 0.9985 \\
\bottomrule
\end{tabular}
\end{table}

Table~\ref{tab:signal} compares three confidence statistics computed from the same option probabilities, each escalating the 1,589 least confident questions (exploratory, on the test set). They are interchangeable: the gain comes from using the answering model's own output distribution, not from a particular formula.

\begin{table}[!tb]
\caption{Gate Statistic at the Same Budget (FS-5, 1,589 Escalations)}
\label{tab:signal}
\centering
\footnotesize
\setlength{\tabcolsep}{3pt}
\begin{tabular}{@{}lrrrr@{}}
\toprule
Statistic & Acc. (\%) & Fixes & Harms & AUROC$_c$ \\
\midrule
Max probability (CG-DIS) & 76.38 & 477 & 153 & 0.819 \\
Margin (top 1 $-$ top 2) & 76.35 & 476 & 153 & 0.818 \\
Negative entropy & 76.40 & 477 & 152 & 0.821 \\
\bottomrule
\end{tabular}
\end{table}

Table~\ref{tab:source} (Section~\ref{sec:results}) and Fig.~\ref{fig:source} give the FS-5 results by source. ``vs rand.'' is the gain over random routing with CG-DIS's per-source budget; AUROC$_c$ is the gate's AUROC for 1.5B correctness, and the last two columns give the AUROC for the questions only 7B answers correctly. Within every source the gate ranks these questions far better than the UA router, whose AUROC stays near 0.5. CG-DIS's kept share follows the strength of the 1.5B model on each source, whereas the UA router's follows the dataset.

\begin{figure*}[!b]
\centering
\includegraphics[width=0.9\textwidth]{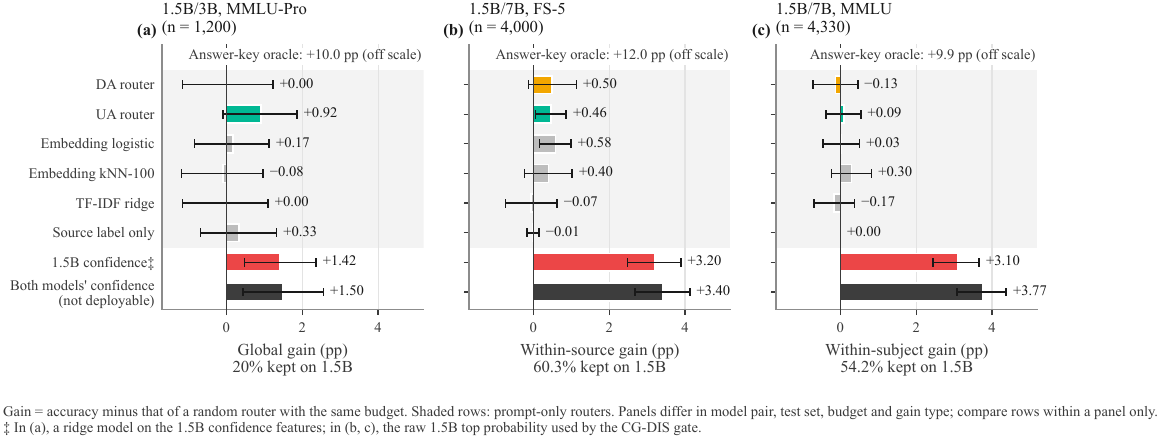}
\caption{Accuracy gain over a random router with the same budget (exploratory analysis of previously scored data; 95\% bootstrap intervals). (a) 1.5B/3B on MMLU-Pro, 20\% kept on 1.5B. (b) 1.5B/7B on FS-5 and (c) on MMLU at CG-DIS's budget, with gains measured within source or subject. Prompt-only routers (shaded) gain at most $+0.9$\pp; the 1.5B confidence gains $+1.4$, $+3.2$ and $+3.1$\pp. The answer-key oracle ($+10.0$, $+12.0$, $+9.9$\pp) is off scale.}
\label{fig:ceiling}
\end{figure*}

\begin{figure*}[t]
\centering
\includegraphics[height=140pt,trim={-8pt 0 0 -10pt},clip]{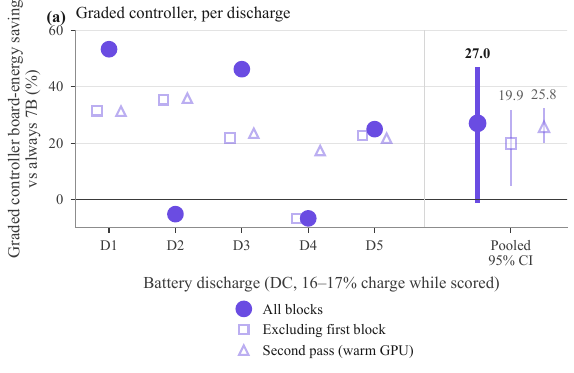}\hspace{24pt}%
\includegraphics[height=140pt]{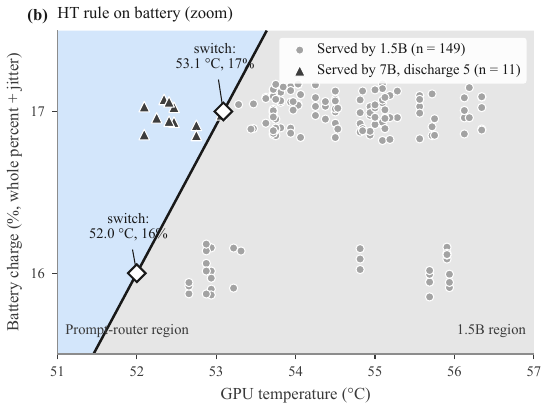}
\caption{Battery operation in detail. (a) Board-energy saving of the graded controller against always-7B in each discharge, with the pooled estimate and 95\% interval; open markers exclude the first (cold-GPU) block or use only the second, warm pass. (b) Requests handled by the HT rule on battery, by GPU temperature and charge; the line is the switching temperature $T^\star(c)$ of~\eqref{eq:tstar}.}
\label{fig:battery}
\end{figure*}

\section{Threshold and Calibration Diagnostics}\label{app:threshold}
Table~\ref{tab:sweep} re-thresholds the frozen FS-5 predictions. It is a diagnostic, not a result: $\tau$ was frozen at 0.98796 before testing. The trade-off is smooth, with no cliff near the frozen threshold. Meeting $\delta=1$\pp{} on FS-5 would have required $\rho=0.553$ ($\tau\approx0.99871$), for a predicted saving of about 23\% by~\eqref{eq:saving}, against 40.8\% measured at the frozen $\tau$.

\begin{table}[!tb]
\caption{Threshold Sweep on the FS-5 Test (Diagnostic)}
\label{tab:sweep}
\centering
\footnotesize
\begin{tabular}{@{}lrrr@{}}
\toprule
$\tau$ & Escalated $\rho$ & Accuracy (\%) & Gap to 7B (pp) \\
\midrule
0.90 & 0.233 & 73.22 & 6.03 \\
0.95 & 0.296 & 74.55 & 4.70 \\
0.97 & 0.334 & 75.28 & 3.97 \\
0.98 & 0.362 & 75.80 & 3.45 \\
\rowcolor{red!8}\textbf{0.98796 (frozen)} & \textbf{0.397} & \textbf{76.38} & \textbf{2.88} \\
0.99 & 0.412 & 76.62 & 2.62 \\
0.995 & 0.463 & 77.28 & 1.97 \\
0.998 & 0.519 & 77.82 & 1.42 \\
0.999 & 0.574 & 78.42 & 0.83 \\
\bottomrule
\end{tabular}
\end{table}

Table~\ref{tab:calrules} asks whether in-domain calibration would have met the target. On the 400-question FS-5 calibration split, which was not used to select $\tau$, the 7B model's advantage was 7.5\pp{} (67.75\% to 75.25\%), against 11.0\pp{} on the test set, and at the frozen $\tau$ the calibration gap was already 1.50\pp. Applying~\eqref{eq:calib} to this split gives a slightly lower threshold and a slightly larger test gap. A rule with a statistical guarantee, requiring the one-sided 95\% upper bound of the paired gap to be at most 1\pp, meets the target on test (0.08\pp) but escalates 78.3\% of requests, which by~\eqref{eq:breakeven} leaves no energy saving ($1-0.783-0.218\approx0$). With a few hundred calibration questions, a 1-point quality guarantee and a meaningful energy saving cannot be certified together; risk-controlling threshold selection~\cite{ltt,conformalcascade} needs more calibration data.

\begin{table}[!tb]
\caption{Threshold Rules Applied to the FS-5 Calibration Split}
\label{tab:calrules}
\centering
\footnotesize
\setlength{\tabcolsep}{3pt}
\resizebox{\columnwidth}{!}{%
\begin{tabular}{@{}lrrr@{}}
\toprule
Rule & $\tau$ & Test $\rho$ & Test gap (pp) \\
\midrule
Frozen $\tau$ (selected on MMLU) & 0.98796 & 0.397 & 2.88 \\
Eq.~\eqref{eq:calib} on FS-5 calibration & 0.98435 & 0.380 & 3.20 \\
One-sided 95\% bound $\le1$\pp, FS-5 calibration & 0.99991 & 0.783 & 0.08 \\
\bottomrule
\end{tabular}}
\end{table}

\section{Prompt-Router Tests and Routing Ceiling}\label{app:ceiling}
Table~\ref{tab:prompt} in Section~\ref{sec:evidence} lists the held-out tests of prompt routers that motivated CG-DIS, with the corresponding CG-DIS results; each router was frozen before its test set was scored once. The linear DA router was the primary policy in the MMLU-Pro test.

Fig.~\ref{fig:ceiling} gives the full exploratory comparison summarised in Fig.~\ref{fig:concept}(b), on previously scored data.

\section{Battery Discharges}\label{app:battery}
Each discharge scored 32 requests per policy in mirrored blocks. The saving of the graded controller against always-7B was $+53.4\%$, $-5.2\%$, $+46.3\%$, $-6.7\%$ and $+25.0\%$ in discharges 1--5 (Fig.~\ref{fig:battery}(a)). The spread comes from the GPU state at the start of a discharge: in discharges 1--4 the first scored block used 1.91--2.63 times the energy of its mirrored block, consistent with the GPU starting at reduced clocks, and an unscored warm-up block added before discharge 5 by a dated amendment brought this ratio to 1.06. On the second, warm pass the saving was 25.8\% $[20.4, 32.1]$ and positive in every discharge; excluding the first block gave 19.9\%. These sensitivity analyses were declared before discharge 5 and are retrospective for discharges 1--4.

Fig.~\ref{fig:battery}(b) shows the HT rule on the same device. Its switching line~\eqref{eq:tstar} passes through 52.0\,$^\circ$C at 16\% and 53.1\,$^\circ$C at 17\%. In discharge 5 the GPU was about 1\,$^\circ$C cooler; 11 requests fell left of the line and the rule passed them to the prompt router, which sent them to 7B, while the other 149 requests, including every request of discharges 1--4, went to 1.5B.

\section{Statistical Details and Decision Cost}\label{app:stats}
\textit{Paired bootstrap.} Question indices are resampled within each FS-5 source ($B=10{,}000$); the 2.5th and 97.5th percentiles of $A(\pi_1)-A(\pi_2)$ form the interval.

\textit{Exact McNemar test.} With $b$ and $c$ discordant pairs, $p=\min\bigl\{1,\,2\sum_{k\le\min(b,c)}\binom{b+c}{k}2^{-(b+c)}\bigr\}$. The three comparisons with prompt routers are Holm-adjusted, and $p$-values below $10^{-6}$ are reported as such in the text.

\textit{Energy.} AC intervals are $t$-intervals over the seven block means ($t_{0.975,6}=2.447$); battery intervals are paired bootstraps over discharges, with 10,000 resamples.

\textit{Decision cost.} The gate is one softmax over $K=4$ logits that already exist, about ten floating-point operations. A prompt router first runs the all-MiniLM-L6-v2 encoder (about 22.7\,M parameters; 3.5\,GFLOPs for a 78-token question) on the CPU before any answer, consistent with the measured 7.9--26.4\,ms. The encoder's cost grows with the prompt length $L$, linearly in its feed-forward layers and quadratically in attention, and is capped by its 256-token window; the gate's cost is $O(K)$ and independent of $L$.

\textit{Worked example.} CG-DIS and always-1.5B differ only on escalated questions, so their discordant pairs are the fixes and harms of Table~\ref{tab:escalation}, $b=477$ and $c=153$, giving $(477-153)/4000=+8.10$\pp.

\end{document}